%% file: main.tex
\documentclass[preprint,12pt]{elsarticle}
\usepackage{amsmath,amssymb,booktabs,tabularx,multirow,graphicx}
\usepackage{tikz}
\usetikzlibrary{arrows.meta,positioning,calc}
\usepackage{algorithm,algpseudocode,enumitem,microtype,placeins,xurl,hyperref,xspace}
\usepackage[margin=1in]{geometry}
\hypersetup{hidelinks,pdfauthor={Aonan Su, Zhonghui Xie, Lizhang Yu, Lifen Chen, Liping Ding, Shixing Liang, Yuanpeng Wu, Shuning Liu, Chong Xue, Wenjian Liu},pdftitle={RSI-ICD: Recursive Self-Improvement of Multi-Agent Workflows for Clinical Coding}}
\newcommand{\method}{RSI-ICD\xspace}
\newcommand{\F}{\operatorname{F}_{\mathrm{micro}}}
\definecolor{ink}{RGB}{37,52,67}
\definecolor{teal}{RGB}{37,122,124}

\input{version}
\journal{arXiv}
\input{generated/ci_rows}
\input{generated/deepseek_rows}
\input{generated/department_rows}
\input{generated/inhouse_rows}
\input{generated/main_rows}
\input{generated/mechanism_rows}
\input{generated/public_repeat_rows}
\input{generated/noise_rows}
\input{generated/structure_rows}

\input{generated/token_rows}
\input{generated/latency_rows}
\input{generated/amortization_rows}

\input{generated/compaction_rows}
\input{generated/compaction_reporting_rows}
\begin{document}
\begin{frontmatter}
\title{RSI-ICD: Recursive Self-Improvement of Multi-Agent Workflows for Clinical Coding}
\author[macau,hospital]{Aonan~Su\fnref{equal}}
\author[trizen]{Zhonghui~Xie\fnref{equal}}
\author[shaoxing]{Lizhang~Yu\fnref{equal}}
\author[trizen]{Lifen~Chen\fnref{equal}}
\makeatletter
\g@addto@macro\elsauthors{\def\authorsep{\unskip,\\}}
\makeatother
\author[hospital]{Liping~Ding}
\author[hospital]{Shixing~Liang}
\author[hospital]{Yuanpeng~Wu}
\author[hospital]{Shuning~Liu}
\makeatletter
\g@addto@macro\elsauthors{\def\authorsep{\unskip,\\}}
\makeatother
\author[trizen]{Chong~Xue\corref{cor1}}
\author[macau]{Wenjian~Liu\corref{cor1}}
\fntext[equal]{Aonan Su, Zhonghui Xie, Lizhang Yu, and Lifen Chen contributed equally and share first authorship.}
\cortext[cor1]{Corresponding authors: Chong Xue and Wenjian Liu.}
\affiliation[macau]{organization={City University of Macau},city={Macao SAR},country={China}}
\affiliation[hospital]{organization={Zhejiang Provincial People's Hospital},city={Hangzhou},state={Zhejiang},country={China}}
\affiliation[trizen]{organization={Hangzhou Trizen Medical Technology Co., Ltd.},city={Hangzhou},postcode={310057},country={China}}
\affiliation[shaoxing]{organization={Shaoxing Second Hospital},city={Shaoxing},postcode={312000},country={China}}
\begin{abstract}
\textbf{Background and Objectives.} Clinical coding workflows can repeatedly omit procedures or lose diagnostic evidence. RSI-ICD traces these errors and automatically revises the multi-agent program that assigns International Classification of Diseases (ICD) codes.

\textbf{Methods.} A review agent checks disputed codes against the clinical record and ICD catalog. A teacher revises prompts and program logic. A verifier compares each frozen revision with its parent on the same records and logs when to reuse an edit. Model weights remain fixed. We evaluated RSI-ICD on MIMIC-IV ICD-9 and ICD-10 cohorts and Chinese inpatient records. We tested input compaction and transfer across models and departments.

\textbf{Results.} On 200 test records per MIMIC-IV cohort, RSI-ICD increased the mean of diagnosis and procedure micro-F1 over the initial workflow by 6.53 percentage points for ICD-9 and 9.90 points for ICD-10. Three independent ICD-10 optimization runs each improved mean F1 on the same test cohort. The selected ICD-10 program processed diagnosis and procedure evidence separately. With matched version selection and output recovery, its mean F1 was 1.55 points higher than that of the prompt-only workflow (95\% CI $-0.55$ to 3.76). In 20 of 24 cases sampled by coding outcome, the workflows first diverged during evidence extraction or handling. Execution traces supported 21 of the 24 explanations.

\textbf{Conclusions.} RSI-ICD improved diagnosis and procedure coding over the initial workflow in both ICD systems. Its revision history links recurring coding errors to program changes and their measured effects on subsequent executions.
\end{abstract}
\end{frontmatter}
\clearpage

\section{Introduction}
Clinical coding maps diagnoses and procedures documented in patient records to International Classification of Diseases (ICD) codes for reimbursement, epidemiological analysis, and clinical research \citep{dong2022coding}. Choosing a code requires the system to determine which findings the record supports, distinguish confirmed findings from suspected or negated ones, and retain the evidence for each decision.

Evidence can be lost between extraction and code selection. For example, an extraction agent may identify a finding correctly but pass only its name to the coding agent. Passing the full record and every retrieved candidate to each agent increases the amount of text the model must process. A coding workflow must preserve the evidence needed at each step while limiting the text passed between agents.

MDACE links codes to supporting spans in MIMIC documents, and CodiEsp provides a non-English clinical coding benchmark and annotations \citep{cheng2023mdace,miranda2020codiesp}. Entity-centered prediction reduces the amount of text processed while retaining information relevant to coding \citep{douglas2025entities}. Code Like Humans distributes coding guidelines across multiple agents \citep{motzfeldt2025clh}.

Execution feedback can guide changes to the workflow itself. Self-Refine revises an answer from self-feedback, and Reflexion stores verbal feedback as reusable experience \citep{madaan2023selfrefine,shinn2023reflexion}. DSPy, automated agent design, and GEPA explore program compilation, agent design, and reflective prompt optimization \citep{khattab2024dspy,hu2025adas,agrawal2026gepa}. Agent Workflow Memory induces reusable workflows from prior tasks, while SkillOpt performs controlled edits to agent skills \citep{wang2025awm,yang2026skillopt}. In clinical coding, a disagreement with a reference code may reflect an error in the workflow, a valid alternative code, or a reference assignment based on documentation outside the supplied record.

RSI-ICD uses clinical evidence to decide which discrepancies warrant a program change. A review agent examines disputed codes, a teacher revises the executable workflow, and a verifier compares each revision with its parent. We ask how much this process improves ICD-9 and ICD-10 coding with fixed model weights, what structural edits add to prompt revision, and how well the revised workflows transfer across models and clinical departments.

\input{method}

\input{evaluation}
\input{results}

\section{Discussion}
\subsection{How revisions change coding decisions}
RSI-ICD links recurring coding errors to program revisions. Running both versions on the same records shows where their handling of the clinical evidence first differs. In 20 of the 24 cases examined, the workflows first diverged during evidence extraction or handling, before the final choice of code. The selected ICD-10 workflow maintained separate evidence for diagnoses and procedures from extraction through code selection.

The prompt-only comparison shows how an interface error can affect the apparent benefit of structural editing. A mismatch between lists and objects accounted for 75 of the 78 failures in the original prompt-only workflow. Selecting on the full validation set and applying the same output recovery rules reduced the failure count to four. The full workflow completed all 200 records. Its mean F1 advantage narrowed to 1.55 percentage points (95\% CI $-0.55$ to 3.76), and it used 48.8\% fewer tokens on records completed by both workflows.

\subsection{Candidate representation and execution cost}
Removing repeated source descriptions from the candidate list reduced token use by \CompactionCompactReduction{}\% while retaining the clinical evidence and candidate identifiers. At similar token use, RSI-ICD scored \CompactionCommonGain{} percentage points above compact $W_0$ on the \CompactionCommonN{} records completed by all three workflows. Compact $W_0$ made a joint coding decision, whereas RSI-ICD coded diagnoses and procedures in separate calls. Mean execution time was \CompactionFullMeanSeconds{} seconds for RSI-ICD and \CompactionCompactMeanSeconds{} seconds for compact $W_0$.

\subsection{Experience, transfer, and clinical scope}
Each round inherits the previous program, including changes to routing and evidence handling. The verifier also records lessons that guide later edits and verification. Removing this memory leaves earlier program changes intact. The full workflow outscored the branch without memory in all three ICD-10 runs, but the ordering varied across the three in-house runs.

In both MIMIC-IV cohorts, workflows optimized from $W_0$ on the target data outperformed the frozen in-house workflow. With DeepSeek, the frozen workflow had the highest mean F1 under both original and reviewed labels.

MIMIC reference codes cover the entire hospital stay. The executor sees only the discharge summary, which may omit details needed to assign an ICD-10-PCS procedure code. An audit of missed procedures could distinguish missing documentation from errors in extraction, retrieval, or code selection.

\subsection{Limitations}
We used retrospective records and a single executor model family for most experiments. In the 398-record in-house comparison, methods differed in how they selected workflows. GEPA ranked higher on all 398 records with original labels. RSI-ICD ranked higher on the common-success subset and on the full cohort with machine-reviewed labels. Independent coders have yet to validate the language model's adjudications in the in-house and DeepSeek studies.

The cross-department study covered three departments at one hospital. Procedure F1 rose in orthopedics and urology and fell in cardiology. A study with clinical coders could measure how often they accept suggestions, how long corrections take, and how the workflow affects final coding accuracy.

\section{Conclusion}
RSI-ICD uses clinical coding feedback to revise an executable workflow while keeping model weights fixed. It improved diagnosis and procedure micro-F1 over the initial workflow in both MIMIC-IV coding systems. All three independent ICD-10 optimization runs improved mean F1 over the initial workflow. The archive links each edit to its paired execution traces, coding outcomes, and conditions for reuse.

\section*{Data availability}
Credentialed users can access MIMIC-IV v3.1 and MIMIC-IV-Note v2.2 through PhysioNet \citep{pollard2026physionet}. Patient records and case-level execution traces are subject to the access conditions of the source datasets.

\begingroup
\small\raggedright
\setlength{\bibsep}{4pt}
\bibliography{references}
\endgroup
\end{document}

%% file: generated/ci_rows.tex
\newcommand{\cirows}{%
ICD-9 & $W_0$ & +6.53 & [+3.88, +9.17] \\
ICD-9 & Frozen transfer & +3.83 & [+1.08, +6.65] \\
ICD-9 & GEPA & -0.16 & [-2.31, +2.06] \\
ICD-9 & SkillOpt & +0.70 & [-1.80, +3.16] \\
ICD-10 & $W_0$ & +9.90 & [+7.22, +12.74] \\
ICD-10 & Frozen transfer & +9.72 & [+7.00, +12.53] \\
ICD-10 & GEPA & +2.19 & [-0.38, +4.86] \\
ICD-10 & SkillOpt & +5.29 & [+3.04, +7.68] \\
}

%% file: generated/deepseek_rows.tex
\newcommand{\deepseekrows}{%
$W_0$ & 38.33 & 54.38 & 137.9 & \textbf{0} \\
Frozen transfer & \textbf{48.75} & \textbf{67.40} & \textbf{56.9} & \textbf{0} \\
GEPA & 41.64 & 60.99 & 122.2 & 1 \\
SkillOpt & 44.08 & 61.30 & 81.6 & 1 \\
\method & 46.83 & 67.24 & 63.9 & \textbf{0} \\
}

%% file: generated/department_rows.tex
\newcommand{\departmentrows}{%
$W_0$ & 66.06 & 53.53 & 59.14 & 37.65 & \textbf{0} \\
GEPA & 61.20 & 41.64 & 49.56 & 28.45 & 15 \\
SkillOpt & 61.78 & 51.67 & 56.28 & 39.67 & \textbf{0} \\
No experience & 59.46 & 57.25 & 58.33 & 39.16 & 3 \\
\method & \textbf{66.15} & \textbf{63.94} & \textbf{65.03} & \textbf{46.43} & \textbf{0} \\
}

%% file: generated/inhouse_rows.tex
\newcommand{\inhouserows}{%
$W_0$ & 45.16 & 61.63 & 44.02 & 60.35 & 11 \\
GEPA & 46.96 & 69.73 & \textbf{46.49} & 68.67 & \textbf{6} \\
SkillOpt & 44.94 & 63.39 & 43.53 & 61.75 & 11 \\
No experience & 48.23 & 71.86 & 46.27 & 69.47 & 14 \\
\method & \textbf{49.49} & \textbf{76.57} & 45.85 & \textbf{70.88} & 39 \\
}

%% file: generated/main_rows.tex
\newcommand{\mainrows}{%
\multicolumn{12}{l}{\textit{MIMIC-IV-ICD-9; Common $n=192$}} \\
$W_0$ & 50.32 & 23.73 & 32.26 & 15.95 & 32.41 & 25.23 & 28.37 & 18.83 & 30.31 & 29.95 & 2 \\
Frozen transfer & \textbf{51.74} & 27.27 & 35.71 & 16.98 & \textbf{39.41} & 24.62 & 30.30 & 18.70 & 33.01 & 33.75 & 3 \\
GEPA & 43.92 & \textbf{35.60} & 39.33 & 18.69 & 35.24 & 34.15 & \textbf{34.69} & 22.38 & \textbf{37.01} & \textbf{37.08} & 2 \\
SkillOpt & 48.54 & 31.81 & 38.43 & 18.43 & 38.58 & 30.15 & 33.85 & 21.81 & 36.14 & 35.69 & \textbf{0} \\
\method & 47.29 & 34.21 & \textbf{39.70} & \textbf{19.58} & 31.27 & \textbf{37.23} & 33.99 & \textbf{23.07} & 36.84 & 36.71 & 1 \\
\addlinespace
\multicolumn{12}{l}{\textit{MIMIC-IV-ICD-10; Common $n=188$}} \\
$W_0$ & 47.41 & 19.71 & 27.85 & 12.95 & 15.88 & 7.56 & 10.25 & 5.86 & 19.05 & 19.13 & 1 \\
Frozen transfer & \textbf{49.43} & 20.91 & 29.39 & 12.70 & 19.63 & 5.88 & 9.05 & 5.74 & 19.22 & 20.58 & 7 \\
GEPA & 44.33 & \textbf{32.22} & \textbf{37.32} & \textbf{16.54} & 22.61 & 12.61 & 16.19 & 9.01 & 26.75 & 27.34 & 1 \\
SkillOpt & 46.73 & 25.66 & 33.13 & 15.30 & 19.32 & 11.20 & 14.18 & 7.92 & 23.66 & 24.34 & 3 \\
\method & 43.18 & 31.70 & 36.56 & 16.50 & \textbf{25.19} & \textbf{18.49} & \textbf{21.32} & \textbf{11.12} & \textbf{28.94} & \textbf{29.32} & \textbf{0} \\
\addlinespace
}

%% file: generated/mechanism_rows.tex
\newcommand{\mechanismrows}{%
1 & 76 & 58.57 & 67.13 & \textbf{71.08} & 62.05 \\
2 & 87 & 55.66 & \textbf{79.21} & 67.77 & 71.67 \\
3 & 95 & 56.60 & 72.05 & \textbf{78.83} & 77.50 \\
\midrule
Mean & -- & 56.94 & \textbf{72.80} & 72.56 & 70.41 \\
}

%% file: generated/public_repeat_rows.tex
\newcommand{\publicrepeatrows}{%
1 & 19.05 (1) & 27.60 (13) & 25.05 (30) & \textbf{27.83} (2) \\
2 & 19.05 (1) & \textbf{28.64} (5) & 26.07 (1) & 22.73 (11) \\
3 & 19.05 (1) & 26.86 (0) & 25.25 (2) & \textbf{27.46} (2) \\
}

%% file: generated/noise_rows.tex
\newcommand{\noiserows}{%
0\% & 23 & 25.79/\textbf{29.35} & 7.54/\textbf{27.72} & 77/\textbf{0} \\
10\% & 74 & \textbf{29.75}/29.36 & \textbf{27.20}/24.64 & \textbf{8}/20 \\
30\% & 96 & 25.86/\textbf{27.40} & 25.89/\textbf{26.78} & \textbf{0}/4 \\
}

%% file: generated/structure_rows.tex
\newcommand{\structurerows}{%
\multicolumn{5}{l}{\textit{Full-validation scoring}} \\
Prompt-only & \textbf{37.05} & 14.77 & 25.91 & 2 \\
\method & 36.56 & \textbf{21.32} & \textbf{28.94} & \textbf{0} \\
\midrule
\multicolumn{5}{l}{\textit{Shared format recovery}} \\
Prompt-only (round 2) & 34.59 & 11.23 & 22.91 & 5 \\
\method & \textbf{37.46} & \textbf{20.49} & \textbf{28.97} & \textbf{0} \\
\midrule
\multicolumn{5}{l}{\textit{Joint controls}} \\
Prompt-only (round 1) & 36.75 & 18.10 & 27.42 & 4 \\
\method & \textbf{37.46} & \textbf{20.49} & \textbf{28.97} & \textbf{0} \\
\midrule
\multicolumn{5}{l}{\textit{One component disabled}} \\
Without evidence repair & \textbf{37.82} & 20.74 & 29.28 & \textbf{0} \\
Without retrieval retry & 37.64 & \textbf{21.40} & \textbf{29.52} & \textbf{0} \\
}

%% file: generated/latency_rows.tex
\newcommand{\latencyrows}{%
ICD-9 & $W_0$ & 36.5 & \textbf{32.3} & 69.6\\
ICD-9 & RSI-ICD & \textbf{34.4} & 33.2 & \textbf{60.2}\\
ICD-9 & GEPA & 67.2 & 57.4 & 145.7\\
ICD-9 & SkillOpt & 63.3 & 51.4 & 171.0\\
ICD-10 & $W_0$ & 46.4 & 35.0 & 125.8\\
ICD-10 & RSI-ICD & \textbf{39.0} & \textbf{34.1} & \textbf{77.2}\\
ICD-10 & GEPA & 73.7 & 70.6 & 128.1\\
ICD-10 & SkillOpt & 58.4 & 51.2 & 122.3\\
}

%% file: generated/amortization_rows.tex
\newcommand{\amortizationrows}{%
ICD-9 & 28.80 & 764 & 68.36 & \textbf{59.44}\\
ICD-10 & 31.74 & 837 & 78.92 & \textbf{72.71}\\
}

%% file: generated/compaction_rows.tex
\newcommand{\CompactionCommonN}{188}
\newcommand{\CompactionGain}{8.07}
\newcommand{\CompactionCILow}{5.68}
\newcommand{\CompactionCIHigh}{10.49}
\newcommand{\CompactWZeroGain}{1.42}
\newcommand{\CompactWZeroCILow}{-0.59}
\newcommand{\CompactWZeroCIHigh}{3.35}
\newcommand{\CompactionWZeroMean}{18.48}
\newcommand{\CompactionWZeroTokens}{81,968}

\newcommand{\CompactionCompactMean}{19.90}
\newcommand{\CompactionCompactTokens}{42,376}
\newcommand{\CompactionCompactCommonMean}{19.80}
\newcommand{\CompactionFullMean}{27.96}
\newcommand{\CompactionFullTokens}{41,911}
\newcommand{\CompactionFullCommonMean}{28.34}
\newcommand{\CompactionCommonGain}{8.53}
\newcommand{\CompactionCompactReduction}{48.3}

\newcommand{\CompactionExtraReduction}{1.1}
\newcommand{\compactionrows}{%
$W_0$ & 28.28 & 8.68 & 18.48 & 8 & 81,968 \\
De-duplicated $W_0$ & 29.23 & 10.56 & 19.90 & 3 & 42,376 \\
\method & \textbf{36.91} & \textbf{19.02} & \textbf{27.96} & \textbf{2} & \textbf{41,911} \\
}

%% file: generated/compaction_reporting_rows.tex
\newcommand{\CompactionCommonCILow}{6.05}
\newcommand{\CompactionCommonCIHigh}{11.06}

\newcommand{\CompactionCompactMeanSeconds}{65.7}
\newcommand{\CompactionCompactMedianSeconds}{51.9}
\newcommand{\CompactionCompactPNinetyFive}{160.2}
\newcommand{\CompactionFullMeanSeconds}{73.8}
\newcommand{\CompactionFullMedianSeconds}{72.4}
\newcommand{\CompactionFullPNinetyFive}{125.9}
\newcommand{\compactiontimingrows}{%
$W_0$ & 75.6 & 63.9 & 173.1 \\
De-duplicated $W_0$ & \textbf{65.7} & \textbf{51.9} & 160.2 \\
\method & 73.8 & 72.4 & \textbf{125.9} \\
}
\newcommand{\compactionfailurerows}{%
Database lock & 1 & 0 & 2 \\
Transport/timeout & 3 & 1 & 0 \\
Output-schema error & 3 & 1 & 0 \\
HTTP 400 & 0 & 1 & 0 \\
Budget interruption & 1 & 0 & 0 \\
}

%% file: method.tex
\section{Methods}
\label{sec:method}
\subsection{Task and Evolving State}
For a clinical record $x$, a workflow produces unordered diagnosis and procedure code sets $(\widehat Y^d,\widehat Y^p)$ with supporting evidence and an execution trace $\tau$. Diagnoses are not separated into primary and secondary categories. A workflow $W=(V,E,P,R)$ comprises agent and tool nodes $V$, information flow $E$, prompts $P$, and executable routing and validation rules $R$.

\begin{figure*}[t]
\centering
\input{figures/overview_en}
\caption{RSI-ICD workflow evolution and evaluation. (A) The teacher edits the latest executed workflow. The revised program is frozen before execution. The answer-review agent applies shared adjudications to the paired outputs, and the verifier uses the traces and code changes to update revision experience. Dashed arrows show how earlier lessons guide the teacher and verifier in later rounds. (B) Completed revisions enter the archive. A fixed validation set determines which workflow proceeds to held-out testing. Test results do not feed back into evolution.}
\label{fig:overview}
\end{figure*}
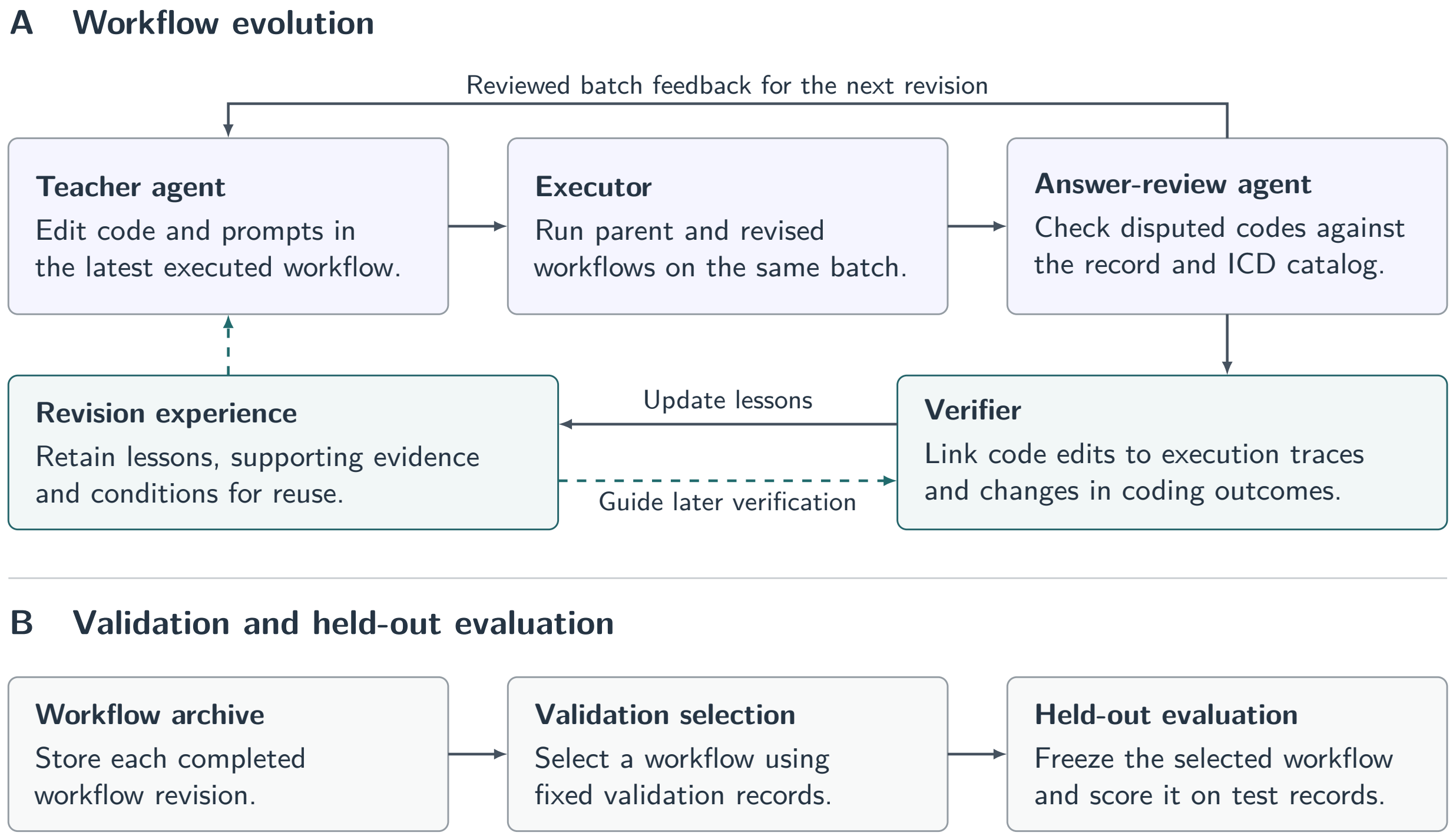

RSI-ICD maintains a program and an experience state,
\begin{equation}
 Z_t=(W_t,S_t^E),\qquad M_t=(S_t^T,S_t^V,L_t),
\end{equation}
where $S^E$ is guidance embedded in the executor, $S^T$ guides teacher edits, $S^V$ guides verifier analysis, and $L$ records the evidence underlying reusable lessons. Updating $Z_t$ changes coding behavior. Updating $M_t$ changes the context used to propose and interpret future revisions. Figure~\ref{fig:overview} shows their interaction.

\subsection{Initial Workflow and Revision Space}
The initial workflow $W_0$ has three model roles and a terminology retrieval stage. Extraction identifies findings, assertion status, and verbatim evidence. Planning converts the findings into queries. Retrieval returns catalog candidates. Coding selects identifiers supported by the findings and descriptions. Deterministic checks validate evidence references, code identifiers, and output structure and remove duplicates. If extraction supplies no valid findings, the workflow can return empty sets without further model calls.

The teacher receives the current program, batch feedback, resource use, and any guidance retained from earlier rounds. It can edit role prompts, information flow, routing, candidate handling, and Python code for validation and recovery. We instruct it to correct recurring errors, preserve correct predictions, and reduce unnecessary computation. The instructions discourage embedding case-specific answers in the program. The models, catalogs, data partitions, scoring rules, and budgets are fixed.

All edits the teacher makes in one round form a single revision. During editing, the teacher may check syntax and interfaces. Once the teacher declares the revision complete, we freeze the program, run it on a predetermined set of probe records, and evaluate it on the full batch. Each protocol fixes the number and selection of probe records. In the controlled experiments, one batch produces one frozen revision.

\subsection{Clinical Feedback and Experience}
A separate review agent inspects discrepancies together with clinical evidence and relevant catalog entries. It can identify a workflow error, accept a supported alternative, correct a reference assignment, or leave a dispute unresolved. Accepted alternatives define one-to-one matching relations between predicted and reference codes. Reference changes are stored in a separate layer. The original references remain available for exact-match evaluation.

Shared adjudications are applied to every compared output within the relevant evaluation pool. Unresolved disputes receive no additional credit. Cached decisions are reusable only when the record, references, catalog, and review policy agree. Development and test review stores are separated. In MIMIC, hospital coders may use documentation beyond the discharge summary. The review agent therefore retains a reference code when the only discrepancy is missing evidence in the summary.

After paired execution, the verifier receives the source diff, teacher rationale, before-and-after traces, adjudications, scores, and token use. It extracts conditional lessons linking an observed failure to an edit and its measured outcome. In the main MIMIC comparison and the in-house mechanism experiments, the verifier retains up to five items of guidance for the teacher and five for its own subsequent analyses. Lessons can be merged, revised, or retired when later evidence contradicts them. These summaries guide later editing without replaying the entire history.

\subsection{Exploration and Validation Selection}
Let $B_t$ denote the new records in round $t$. The executor runs the current workflow on $B_t$ and runs its frozen revision on the same records. The verifier compares the paired outputs and execution traces. We archive every revision and use the latest one as the starting point for the next round, even when its score declines.

We select the workflow for deployment from the archive. For eligible workflows $\mathcal H$ and selection cohort $D_v^\circ$, we choose
\begin{equation}
 W^\star=\arg\max_{W\in\mathcal H} Q(W;D_v^\circ),\qquad
 Q=\tfrac12(F_{\mathrm{micro},d}+F_{\mathrm{micro},p}).
 \label{eq:select}
\end{equation}
We recommend scoring the full validation set ($D_v^\circ=D_v$) with empty predictions for failed executions. Ties prefer fewer failures and then the earlier archived version. MIMIC and DeepSeek use original references for selection, while the in-house mechanism experiments use reviewed references. The initial workflow is eligible, and the selected workflow is frozen before testing.

The main 210-record MIMIC studies and the initial structural and label-noise analyses used the shared successful subset $D_v^{\cap}$, with ties resolved by fewer failures, fewer known tokens, and then the earlier version. In sensitivity analyses, we rescored archived candidates on the full validation set. The three independent ICD-10 optimization sessions and the joint structural control use the full-validation rule.

\begin{algorithm}[t]
\caption{Execution-grounded workflow evolution}
\label{alg:rsi}
\small
\begin{algorithmic}[1]
\Require $W_0$, initial experience $M_0$, batches $B_{1:T}$, fixed validation set $D_v$
\State $W\gets W_0$; $\mathcal H\gets\{W_0\}$
\For{$t=1,\ldots,T$}
 \State Execute or reuse $W$ on $B_t$; review discrepancies
 \State Teacher edits $W$ using batch feedback and $M_{t-1}$
 \State Statically check and freeze completed revision $W'$
 \State Probe $W'$ on four fixed records; evaluate on $B_t$
 \State Review shared differences and rescore paired outputs
 \State $M_t\gets\mathrm{Verify}(M_{t-1},\Delta W,\tau,\text{outcomes})$
 \State $\mathcal H\gets\mathcal H\cup\{W'\}$; $W\gets W'$
\EndFor
\State Select $W^\star$ on $D_v$ using Eq.~\ref{eq:select}
\State Freeze $W^\star$ and evaluate held-out records
\end{algorithmic}
\end{algorithm}

%% file: figures/overview_en.tex
\begin{tikzpicture}[
  x=1bp,y=1bp,
  panel/.style={anchor=west,inner sep=0pt,font=\sffamily\bfseries\fontsize{11}{13}\selectfont,text=ink},
  card/.style={rectangle,rounded corners=3bp,draw=ink!49,line width=.55bp,
    fill=blue!4,align=left,text=ink,text width=123bp,inner xsep=8.5bp,
    inner ysep=6bp,minimum height=56bp,outer sep=0pt,
    font=\sffamily\fontsize{9.4}{11.8}\selectfont},
  experience/.style={card,text width=158bp,minimum height=49bp,fill=teal!6,draw=teal!70!ink},
  evaluation/.style={card,fill=ink!3,minimum height=49bp},
  flowArrow/.style={-{Latex[length=4.4bp,width=3.5bp]},draw=ink!85,line width=.85bp},
  guidance/.style={flowArrow,dashed,draw=teal!88!black},
  edgeText/.style={inner sep=1bp,text=ink,font=\sffamily\fontsize{8.5}{10}\selectfont}
]
\node[panel] at (0,0) {A\quad Workflow evolution};
\node[card] (teacher) at (70,-65) {
  \textbf{Teacher agent}\\[2bp]
  Edit code and prompts in\\
  the latest executed workflow.};
\node[card] (executor) at (229,-65) {
  \textbf{Executor}\\[2bp]
  Run parent and revised\\
  workflows on the same batch.};
\node[card] (review) at (388,-65) {
  \textbf{Answer-review agent}\\[2bp]
  Check disputed codes against\\
  the record and ICD catalog.};

\draw[flowArrow] (teacher.east) -- (executor.west);
\draw[flowArrow] (executor.east) -- (review.west);
\draw[flowArrow] (review.north) -- (388,-26) -- (70,-26) -- (teacher.north);
\node[edgeText,above=2bp] at (229,-26) {Reviewed batch feedback for the next revision};

\node[experience] (memory) at (87.5,-137) {
  \textbf{Revision experience}\\[2bp]
  Retain lessons, supporting evidence\\
  and conditions for reuse.};
\node[experience] (verifier) at (370.5,-137) {
  \textbf{Verifier}\\[2bp]
  Link code edits to execution traces\\
  and changes in coding outcomes.};
\draw[flowArrow] (review.south) -- (verifier.north -| review.south);
\draw[guidance] (memory.north -| teacher.south) -- (teacher.south);
\draw[flowArrow] ([yshift=9bp]verifier.west) -- ([yshift=9bp]memory.east)
  node[edgeText,midway,above=2bp] {Update lessons};
\draw[guidance] ([yshift=-9bp]memory.east) -- ([yshift=-9bp]verifier.west)
  node[edgeText,midway,below=2bp] {Guide later verification};

\draw[ink!25,line width=.5bp] (0,-177) -- (458,-177);
\node[panel] at (0,-191) {B\quad Validation and held-out evaluation};
\node[evaluation] (archive) at (70,-233) {
  \textbf{Workflow archive}\\[2bp]
  Store each completed\\
  workflow revision.};
\node[evaluation] (selection) at (229,-233) {
  \textbf{Validation selection}\\[2bp]
  Select a workflow using\\
  fixed validation records.};
\node[evaluation] (test) at (388,-233) {
  \textbf{Held-out evaluation}\\[2bp]
  Freeze the selected workflow\\
  and score it on test records.};
\draw[flowArrow] (archive.east) -- (selection.west);
\draw[flowArrow] (selection.east) -- (test.west);
\end{tikzpicture}

%% file: evaluation.tex
\section{Experimental Design}
\label{sec:design}
\subsection{Datasets and Partitions}
We fixed the data partitions for each study before execution (Table~\ref{tab:design}). Evolution records supplied feedback for revisions, validation records guided workflow selection, and test records measured performance after selection. The mechanism and cross-model studies reused the cohorts specified below.

\begin{table*}[t]
\centering\small
\caption{Experimental cohorts and record counts.}
\label{tab:design}
\setlength{\tabcolsep}{5pt}
\newcommand{\cohortentry}[2]{\textbf{#1}\newline{\footnotesize #2}}
\begin{tabularx}{\textwidth}{@{}>{\raggedright\arraybackslash}X c c c c@{}}
\toprule
& \multicolumn{2}{c}{Development records} & \multicolumn{2}{c}{Test records}\\
\cmidrule(lr){2-3}\cmidrule(l){4-5}
Study & Evolution & Validation & Total & Common $n$\\
\midrule
\cohortentry{MIMIC-IV ICD-9}{Target evolution on official diagnosis and procedure codes.}
  & 210 & 40 & 200 & 192\\
\addlinespace[4pt]
\cohortentry{MIMIC-IV ICD-10}{Target evolution on official diagnosis and procedure codes.}
  & 210 & 40 & 200 & 188\\
\addlinespace[4pt]
\cohortentry{ICD-10 optimization, three seeds}{Independent runs on the same 200 test patients with official codes.}
  & 110 & 40 & 200 & 157, 182, 195\\
\addlinespace[4pt]
\cohortentry{In-house ICD}{Chinese inpatient records with original and shared reviewed labels.}
  & 210 &
  \begin{tabular}[t]{@{}r@{\hspace{4pt}}l@{}}
    0  & \footnotesize (RSI-ICD variants)\\
    10 & \footnotesize (GEPA and SkillOpt)
  \end{tabular}
  & 398 & 350\\
\addlinespace[4pt]
\cohortentry{In-house mechanisms, three~seeds}{Experience and feedback ablations using shared reviewed labels.}
  & 60 & 30 & 100 & 76, 87, 95\\
\addlinespace[4pt]
\cohortentry{In-house ICD, DeepSeek}{Executor substitution and re-evolution with original and reviewed labels.}
  & 60 & 30 & 100 & 98\\
\addlinespace[4pt]
\cohortentry{Three clinical departments}{Frozen transfer on 50 records per department with procedure labels only.}
  & 0 & 0 & 150 & 132\\
\bottomrule
\end{tabularx}
\par\smallskip
\parbox{\textwidth}{\footnotesize\raggedright
Validation counts refer to separate validation records. Both RSI-ICD variants (full and no-experience) selected workflows on the evolution batches in the in-house ICD comparison. GEPA and SkillOpt each used a fixed set of 10 validation records. Common $n$ counts test records completed by all methods in a comparison. Counts for repeated runs follow seed order. The three in-house mechanism runs used the same 100 test records.}
\end{table*}

\paragraph{MIMIC-IV}
We linked discharge summaries from MIMIC-IV-Note v2.2 \citep{johnson2023notes} to hospital diagnosis and procedure codes in MIMIC-IV v3.1 \citep{johnson2023mimic,johnson2024mimic31}. For ICD-9 and ICD-10 separately, we split patients into disjoint evolution, validation, and test sets. The first 110 evolution records formed batches of 37, 37, and 36. We then added two batches of 50 new records each, keeping the same 40 validation and 200 test records. Evaluation covered all assigned codes regardless of frequency.

The ICD-9 cohort used ICD-9-CM diagnosis and procedure codes. The ICD-10 cohort used ICD-10-CM diagnoses and ICD-10-PCS procedures. Each system had a separate index of the corresponding official English dictionaries. Local BM25 retrieval returned up to 16 candidates and supported exact identifier lookup. Codes retained their official representation without decimal points. Neither the retrieval system nor the executor had access to held-out reference labels.

\paragraph{Independent ICD-10 optimization}
We repeated ICD-10 optimization three times, varying the order of development records with seeds 20261124--20261126. All runs used the same 110 evolution records, 40 validation records, and 200 test patients. We compared RSI-ICD, its no-experience branch, and native GEPA against a shared $W_0$. Both RSI-ICD branches processed batches of 37, 37, and 36 records and reused four probe outputs within each batch. GEPA retained its native search and validation feedback. The methods shared the executor, terminology catalog, and format recovery for the original model roles. We scored all archived candidates on all 40 validation records for final selection.

\paragraph{In-house ICD}
We used an in-house clinical coding dataset pairing Chinese inpatient records with diagnosis and procedure codes. Diagnoses followed the Chinese clinical extension of ICD-10 and procedures the Chinese ICD-9-CM-3 catalog. A fixed local terminology index supported retrieval. The main comparison used 210 evolution records and 398 held-out test records.

For each of three seeds, the mechanism experiments used 60 evolution, 30 validation, and 100 test records. We repeated execution with DeepSeek on the third seed's partition. To assess transfer across departments, we applied the frozen workflows to 50 surgical records each from cardiology, orthopedics, and urology at the source hospital. These records carried procedure labels only.

\subsection{Systems and Implementation}
We compared RSI-ICD with $W_0$, GEPA, and SkillOpt. GEPA optimizes instructions through reflective evolutionary search. SkillOpt uses its own editing and validation procedures to revise coding guidance. Both retained their update procedures and candidate pools as we extended MIMIC-IV optimization from 110 to 210 records. We matched the number of evolution records across optimizers. The number of model requests varied by method.

Within each study, all methods optimized on the target data started from the same $W_0$ and shared the execution model, terminology resources, and task interface. GEPA and SkillOpt edit textual guidance. RSI-ICD can also change program structure. To test the contribution of structural editing, we ran a matched RSI-ICD branch that could revise prompts while the code remained fixed. In the MIMIC-IV and DeepSeek studies, we also evaluated the frozen in-house RSI-ICD workflow directly on the target data.

The MIMIC-IV and in-house mechanism studies used \texttt{qwen3.8-27b} with temperature zero and reasoning disabled. The 398-record in-house comparison used the \texttt{Qwen3.8-27B} route. The cross-model study requested \texttt{deepseek-v4-flash}. Independent Codex agents served as teacher, verifier, and adjudicator. Execution logs recorded the requested and returned model identifiers, failed transport attempts, and retries.

\subsection{Metrics and Statistical Analysis}
For pooled true positives, false positives, and false negatives,
\begin{equation}
 P=\frac{\mathrm{TP}}{\mathrm{TP}+\mathrm{FP}},\quad
 R=\frac{\mathrm{TP}}{\mathrm{TP}+\mathrm{FN}},\quad
 \F=\frac{2\mathrm{TP}}{2\mathrm{TP}+\mathrm{FP}+\mathrm{FN}}.
\end{equation}
Our primary outcome, mean F1, gives equal weight to diagnosis and procedure micro-F1. Procedure-only studies use procedure micro-F1. Label-macro-F1 averages F1 over all codes in the predictions or references for a cohort. Codes found only in predictions receive zero. Accepted alternatives are credited to their matched reference label in reviewed scoring.

We scored all 200 MIMIC-IV test records in each coding system. For failed executions, we assigned empty predictions and retained the reference codes. We counted an execution as successful if it returned a valid output. The records that all methods completed formed the common-success cohort for sensitivity analyses and paired token comparisons. Failure counts cover the full assigned cohort.

We scored MIMIC-IV predictions against the original official labels. For the in-house and DeepSeek studies, we reported scores against both the original labels and a shared set of labels reviewed by a language model. Test adjudications were isolated from optimization.

We estimated percentile 95\% confidence intervals for score differences from 20,000 paired bootstrap samples. Each sample used the same records with the same multiplicities for both methods, and we recomputed pooled F1 for each method. We analyzed each seed separately because the runs shared test patients.

We measured execution cost as input plus output tokens per common-success record, excluding optimization and test adjudication. We tallied executor and meta-agent tokens by optimizer. We tracked shared validation and review costs and requests with missing token counts outside these totals.

\paragraph{Operational measurements}
On the same cohorts, we summarized elapsed time per record by the mean, median, and 95th percentile. We timed the final attempt, including local processing and request queuing. Earlier failed attempts and preliminary readiness checks fell outside the timer. The latency summaries are descriptive because runs differed in calendar time and concurrency.

For $N$ records, RSI-ICD uses $O_e+N e_\star$ known executor tokens. Here $O_e$ covers optimization and validation attributed to RSI-ICD, and $e_\star$ is its mean token use per record. The initial workflow $W_0$ uses $N e_0$ tokens. When $e_0>e_\star$, the number of records needed to offset the initial executor cost is
\begin{equation}
 N_e^\star=\left\lceil\frac{O_e}{e_0-e_\star}\right\rceil .
 \label{eq:amortization}
\end{equation}

\paragraph{Fixed context-compaction control}
In a post hoc analysis, we reran three frozen programs on the same 200 ICD-10 test records. We compared $W_0$, a compact version of $W_0$, and the RSI-ICD workflow $W_3$ previously selected on the full validation set. Based on development traces, we removed nested \texttt{local\_source} metadata from the copy of the candidate list sent to the coding model. Compact $W_0$ retained the original prompts, clinical fields, candidate order, retrieval and validation rules, and full provenance at runtime.

All three programs used the same model service, terminology catalog, and lossless JSON format recovery. We tested each program on four fixed development records and rotated execution order across matched blocks. We set case and request concurrency to five for these checks and the first ten test records, then to ten for all programs. We scored all 200 records against official labels and compared token use on records completed by all three programs. The analysis included failed and interrupted attempts.

\subsection{Mechanism and Scaling Studies}
In the in-house study, we compared the full workflow with two variants over three rounds of 20 records per seed. One variant removed the teacher's and verifier's memory between rounds but retained program edits. The other retained memory and used unreviewed feedback. All three methods used the same partitions for each seed.

We compared structural and prompt-only editing on 110 evolution, 40 validation, and 200 test records per MIMIC-IV coding system. On ICD-10, we tested full-set validation and shared format recovery separately and together. In the joint control, we scored all seven archived candidates on all 40 validation records using a common deterministic JSON adapter for extraction, planning, and coding. The full workflow retained its internal recovery logic. After selecting a version for each branch, we reused the 200 matching test outputs for the full workflow and ran the selected prompt-only workflow on the same records. We then disabled either evidence normalization and repair or conditional procedure retrieval and recoding in the frozen full workflow, keeping the prompts fixed.

We compared $W_0$ and the first three revisions on records completed at every checkpoint. For the comparison of 110 and 210 evolution records, we used records completed in all eight conditions. To assess request budgets retrospectively, we restricted archived checkpoints to those within 500, 1,000, 2,000, or 4,000 executor requests.

Two further ICD-10 studies each used 60 evolution, 30 validation, and 100 test records. We perturbed 0\%, 10\%, or 30\% of label instances in the evolution batches using equal proportions of omissions and substitutions. Validation and test labels remained intact. The reviewed and raw feedback branches both retained memory. The transfer study varied only the initial experience. We initialized the workflow with no rules, rules from a related domain, or rules from a different domain and then optimized each workflow on the target data.

Six independent Codex analyses identified the earliest differences in execution traces for 24 MIMIC-IV cases. We sampled six improvements and six regressions per coding system.

%% file: results.tex
\section{Results}
\subsection{Main MIMIC Comparisons}
\begin{table*}[t]
\centering\small
\setlength{\tabcolsep}{2pt}
\caption{Final MIMIC comparison after 210 evolution records per optimized method. All quality values are percentages under official exact matching. M-F1 is label-macro-F1. Diagnosis and procedure metrics and their mean F1 use all 200 test records, with failed outputs scored as empty. Common is mean F1 on the shared successful subset. Fail counts cover all 200 records. Bold indicates the best observed value for each metric within a coding system.}
\label{tab:main}
\begin{tabular*}{\textwidth}{@{\extracolsep{\fill}}lrrrrrrrrrrr@{}}
\toprule
& \multicolumn{4}{c}{Diagnosis} & \multicolumn{4}{c}{Procedure} & \multicolumn{2}{c}{Mean F1} & \\
\cmidrule(lr){2-5}\cmidrule(lr){6-9}\cmidrule(lr){10-11}
Method & Prec. & Rec. & F1 & M-F1 & Prec. & Rec. & F1 & M-F1 & All & Common & Fail\\
\midrule
\mainrows
\bottomrule
\end{tabular*}
\end{table*}

RSI-ICD improved mean F1 over $W_0$ on both MIMIC-IV cohorts of 200 test records (Table~\ref{tab:main}). On ICD-9, mean F1 rose from 30.31\% to 36.84\%, a gain of 6.53 percentage points (95\% CI 3.88--9.17). On ICD-10, it rose from 19.05\% to 28.94\%, a gain of 9.90 points (7.22--12.74). Optimizing on the target cohort improved mean F1 over frozen transfer by 3.83 and 9.72 points, respectively (Table~\ref{tab:ci}).

Higher recall accounted for most of the ICD-9 gain. On ICD-10, both precision and recall increased for procedures, more than doubling procedure F1 from 10.25\% to 21.32\%. For diagnoses, recall rose from 19.71\% to 31.70\% as precision fell from 47.41\% to 43.18\%.

GEPA achieved the highest mean F1 on ICD-9 (37.01\%), followed by RSI-ICD (36.84\%) and SkillOpt (36.14\%). On ICD-10, RSI-ICD scored 28.94\%, GEPA 26.75\%, and SkillOpt 23.66\%. The paired intervals for RSI-ICD versus GEPA included zero in both systems. RSI-ICD led SkillOpt by 5.29 points on ICD-10 (3.04--7.68). Macro-F1 also rose relative to $W_0$, although GEPA scored slightly higher than RSI-ICD on ICD-10 diagnosis macro-F1. On records completed by all methods, the ranking of the three optimizers was unchanged and RSI-ICD gained 6.76 and 10.19 points over $W_0$.

The original selection used 40 of 40 ICD-9 and 30 of 40 ICD-10 validation records. Scoring all 40 records in each system selected the same round~3 RSI-ICD workflows. Both remained the top choices at validation completion thresholds of 90\%, 95\%, and 100\%.

\begin{table}[t]
\centering\small
\caption{RSI-ICD minus each comparator across all 200 test records per system, including failures. Mean F1 differences and paired 95\% intervals are in percentage points.}
\label{tab:ci}
\begin{tabular}{@{}llrr@{}}
\toprule
System & Comparator & Difference & 95\% CI\\
\midrule
\cirows
\bottomrule
\end{tabular}
\end{table}

\begin{figure*}[t]
\centering\includegraphics[width=\textwidth]{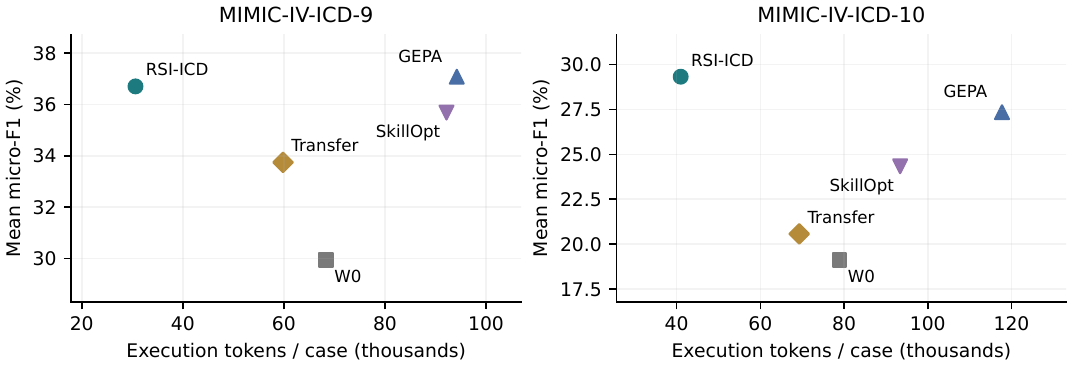}
\caption{Coding quality and execution cost after 210 evolution records, on common-success cohorts of 192 ICD-9 and 188 ICD-10 records. RSI-ICD uses the fewest execution tokens in both systems. It has the highest mean F1 on ICD-10, while GEPA has a slightly higher ICD-9 point estimate.}
\label{fig:cost}
\end{figure*}

\subsection{Execution Efficiency and Evolution Dynamics}
RSI-ICD used 30,634 tokens per record on ICD-9 and 40,968 on ICD-10 (Figure~\ref{fig:cost}). Relative to $W_0$ (68,356 and 78,916 tokens), these figures represent reductions of 55.2\% and 48.1\%. Relative to GEPA, the reductions were 67.5\% and 65.2\%.

The revised workflows made more calls with shorter inputs. RSI-ICD averaged 4.91 calls per record on ICD-9 and 5.07 on ICD-10, compared with about three for $W_0$. Input tokens per record fell from 66,342 to 28,278 on ICD-9 and from 76,755 to 38,452 on ICD-10. Output tokens rose from 2,015 to 2,356 and from 2,161 to 2,515, respectively.

\begin{figure*}[t]
\centering\includegraphics[width=\textwidth]{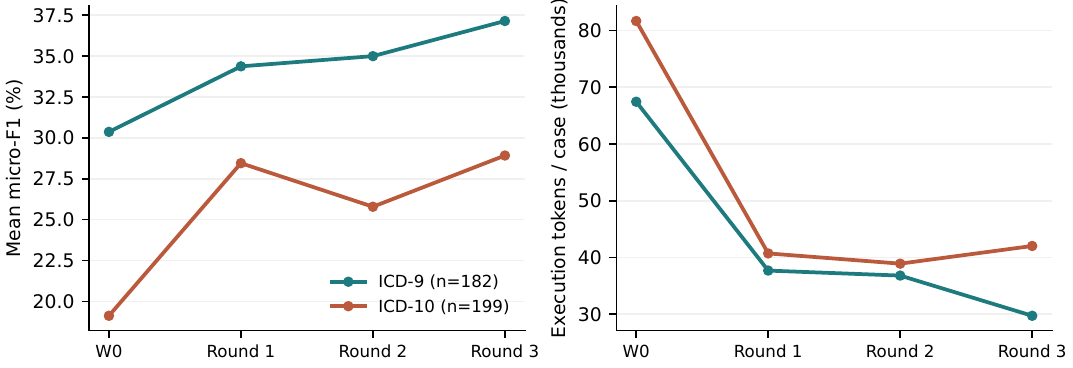}
\caption{Retrospective trajectories of mean F1 and token use over the first three rounds. Each checkpoint uses the same records within each coding system (182 for ICD-9 and 199 for ICD-10). All workflows shown completed these records.}
\label{fig:trajectory}
\end{figure*}

ICD-9 mean F1 increased in each of the first three rounds. ICD-10 mean F1 fell in round~2 and recovered in round~3, which started from the lower-scoring revision (Figure~\ref{fig:trajectory}). Each revision used fewer tokens than $W_0$.

Extending evolution from 110 to 210 records left both round~3 RSI-ICD workflows and their predictions unchanged. On the records shared across all eight conditions, GEPA gained 5.05 points on ICD-10 (95\% CI 2.38--7.81) and 1.41 on ICD-9 ($-0.61$ to 3.50). SkillOpt changed by $+0.20$ and $-0.20$ points, respectively.

In the retrospective budget analysis, no RSI-ICD revision met the 500-request limit. With a limit of 1,000 requests, ICD-10 mean F1 reached 28.21\% for RSI-ICD, 21.66\% for GEPA, and 23.25\% for SkillOpt. On ICD-9, RSI-ICD scored 35.18\% at 1,000 requests and 37.31\% at 2,000.

During optimization on 210 records, RSI-ICD used 28.80 million executor tokens on ICD-9 and 31.74 million on ICD-10. The corresponding totals were 62.58 and 58.68 million for GEPA and 57.60 and 52.73 million for SkillOpt. Meta-agent token counts were 66.88 and 88.72 million for RSI-ICD, 51.65 and 68.50 million for GEPA, and 67.53 and 77.03 million for SkillOpt.

\subsection{Observed Latency and Resource Amortization}
\begin{table}[t]
\centering\small
\caption{Archived final-attempt elapsed time in seconds. ICD-9 $n=192$ and ICD-10 $n=188$ are common-success cohorts. P95 is the 95th percentile. Runs differ in service conditions and concurrency.}
\label{tab:latency}
\begin{tabular}{@{}llrrr@{}}
\toprule
System & Method & Mean & Median & P95\\
\midrule
\latencyrows
\bottomrule
\end{tabular}
\end{table}

Mean execution time fell from 36.5 seconds for $W_0$ to 34.4 seconds for RSI-ICD on ICD-9 and from 46.4 to 39.0 seconds on ICD-10 (Table~\ref{tab:latency}). The median rose slightly on ICD-9 (32.3 to 33.2 seconds) and fell slightly on ICD-10 (35.0 to 34.1 seconds).

\begin{table}[t]
\centering\small
\caption{Executor tokens used for optimization and deployment. $O_e$ measures optimization and validation in millions of tokens. $N_e^\star$ is the number of records needed to offset $O_e$. The last two columns report total executor tokens in millions at $N=1{,}000$. Bold indicates the lower total.}
\label{tab:amortization}
\begin{tabular}{@{}lrrrr@{}}
\toprule
System & $O_e$ & $N_e^\star$ & $W_0$ & RSI-ICD\\
\midrule
\amortizationrows
\bottomrule
\end{tabular}
\par\smallskip
\parbox{\textwidth}{\footnotesize\raggedright
Totals include recorded executor usage only. For ICD-9 and ICD-10, respectively, RSI-ICD also used 66.88 and 88.72 million meta-agent tokens. Token counts were missing for 3 executor and 0 meta-agent requests on ICD-9 and for 7 executor and 4 meta-agent requests on ICD-10.}
\end{table}

At the observed rates, the per-record savings offset the executor tokens used for optimization and validation after 764 ICD-9 records and 837 ICD-10 records (Table~\ref{tab:amortization}). At 200 records, RSI-ICD used 34.93 million executor tokens on ICD-9 and 39.94 million on ICD-10, compared with 13.67 and 15.78 million for $W_0$. At 1,000 records, RSI-ICD used fewer executor tokens in both systems.

\subsection{Effects of Candidate List Compaction}
Across 74 ICD-10 development records, $W_0$ retrieved 17,221 candidates with 24,270 nested provenance entries. Removing the nested \texttt{local\_source} fields reduced the serialized candidate lists from 12.77 to 6.33 MB (50.4\%) while preserving clinical content and runtime provenance.

\begin{table}[t]
\centering\small
\setlength{\tabcolsep}{2.5pt}
\caption{Fixed compaction control on the same 200 ICD-10 test records after rerunning all three workflows. D/P are diagnosis/procedure Micro-F1 (\%); mean F1 includes failures as empty predictions. Tokens are per-record input plus output on \CompactionCommonN{} common-success records, with no missing usage in that subset.}
\label{tab:compaction}
\begin{tabular}{@{}lrrrrr@{}}
\toprule
Method & D-F1 & P-F1 & Mean & Fail & Tokens\\
\midrule
\compactionrows
\bottomrule
\end{tabular}
\end{table}

On all 200 ICD-10 test records, mean F1 was \CompactionWZeroMean\% for $W_0$, \CompactionCompactMean\% for compact $W_0$, and \CompactionFullMean\% for RSI-ICD (Table~\ref{tab:compaction}). Compaction alone raised mean F1 by \CompactWZeroGain{} points (95\% CI \CompactWZeroCILow{} to \CompactWZeroCIHigh). RSI-ICD scored \CompactionGain{} points above compact $W_0$ (\CompactionCILow--\CompactionCIHigh). On the \CompactionCommonN{} records completed by all three workflows, this difference was \CompactionCommonGain{} points (\CompactionFullCommonMean\% vs.\ \CompactionCompactCommonMean\%, paired 95\% CI \CompactionCommonCILow--\CompactionCommonCIHigh).

On these same records, compaction reduced token use from \CompactionWZeroTokens{} to \CompactionCompactTokens{} tokens per record (\CompactionCompactReduction\%). RSI-ICD used \CompactionFullTokens{} tokens per record, \CompactionExtraReduction\% fewer than compact $W_0$.

\begin{table}[t]
\centering\small
\caption{Timing and failure sources in the fixed compaction control. Panel A reports seconds on the same \CompactionCommonN{} common-success records. Panel B reports terminal failures on all 200 records per method. Compact denotes compact $W_0$. Bold marks the shortest observed time in each column of panel A.}
\label{tab:compaction_operations}
\textbf{A. Execution time}\par\smallskip
\begin{tabular}{@{}lrrr@{}}
\toprule
Method & Mean & Median & P95\\
\midrule
\compactiontimingrows
\bottomrule
\end{tabular}
\par\smallskip
\textbf{B. Failure source}\par\smallskip
\begin{tabular}{@{}lrrr@{}}
\toprule
Source & $W_0$ & Compact & RSI-ICD\\
\midrule
\compactionfailurerows
\bottomrule
\end{tabular}
\end{table}

RSI-ICD had a longer mean execution time than compact $W_0$ (\CompactionFullMeanSeconds{} vs.\ \CompactionCompactMeanSeconds{} seconds) and a higher median (\CompactionFullMedianSeconds{} vs.\ \CompactionCompactMedianSeconds{} seconds). Its 95th percentile was lower (\CompactionFullPNinetyFive{} vs.\ \CompactionCompactPNinetyFive{} seconds, Table~\ref{tab:compaction_operations}A).

Execution failed on eight records for $W_0$, three for compact $W_0$, and two for RSI-ICD (Table~\ref{tab:compaction_operations}B). Database locks caused both RSI-ICD failures. One $W_0$ execution reached the budget limit and remained in the analysis under the no-resend rule.

\subsection{In-house Coding and Transfer}
\begin{table*}[t]
\centering\small
\caption{In-house ICD and cross-model results. Raw scores use original labels. Reviewed scores use shared machine adjudications. We selected DeepSeek workflows on original validation labels and used reviewed test scores for secondary analysis. Failures are out of 398 and 100, respectively. Tokens are thousands per common-success record.}
\label{tab:transfer}
\begin{minipage}[t]{\textwidth}
\centering
\textit{(a) In-house ICD, common $n=350$}\par\smallskip
\begin{tabular}{@{}lrrrrr@{}}
\toprule
 & \multicolumn{2}{c}{Common350} & \multicolumn{2}{c}{All398} & \\
Method & Raw & Reviewed & Raw & Reviewed & Fail\\
\midrule
\inhouserows
\bottomrule
\end{tabular}
\end{minipage}\par\medskip
\begin{minipage}[t]{\textwidth}
\centering
\textit{(b) DeepSeek, common $n=98$}\par\smallskip
\begin{tabular}{@{}lrrrr@{}}
\toprule
Method & Raw & Reviewed & Tokens & Fail\\
\midrule
\deepseekrows
\bottomrule
\end{tabular}
\end{minipage}
\end{table*}

Across all 398 in-house records, mean F1 against the original labels was 45.85\% for RSI-ICD and 46.49\% for GEPA (Table~\ref{tab:transfer}a). RSI-ICD failed on 39 records and GEPA on six. On the 350 records completed by all methods, the ranking reversed (49.49\% vs.\ 46.96\%). RSI-ICD also had the highest reviewed score on this subset. With machine-reviewed labels on all 398 records, RSI-ICD scored 10.53 points above $W_0$ (95\% CI 8.00--12.97) and 2.21 points above GEPA ($-0.22$ to 4.54).

With DeepSeek, optimizing RSI-ICD on the target model raised mean F1 against the original labels by 8.50 points over $W_0$ (95\% CI 5.52--11.48). The frozen workflow achieved the highest mean F1 under both scoring rules. Both RSI-ICD workflows used fewer tokens than $W_0$ (Table~\ref{tab:transfer}b).

\begin{table}[t]
\centering\small
\setlength{\tabcolsep}{3pt}
\caption{Procedure coding after frozen transfer across departments on 132 common-success surgical records. P and R denote precision and recall. Macro is label-macro-F1. Failures are out of 150 assigned records.}
\label{tab:departments}
\begin{tabular}{@{}lrrrrr@{}}
\toprule
Method & P & R & Micro-F1 & Macro & Fail\\
\midrule
\departmentrows
\bottomrule
\end{tabular}
\end{table}

On the 132 surgical records completed by all methods (Table~\ref{tab:departments}), frozen RSI-ICD improved procedure F1 by 5.89 points over $W_0$ (95\% CI 1.69--10.24) and by 8.75 over SkillOpt (5.18--12.35). Token use fell from 17,216 per record for $W_0$ to 9,701 for RSI-ICD. Across all 150 records, procedure F1 was 62.89\% for RSI-ICD and 58.46\% for $W_0$. F1 increased in orthopedics and urology and fell from 68.49\% to 64.83\% in cardiology.

\subsection{Structural Editing, Memory, and Feedback}
\begin{table}[t]
\centering\small
\setlength{\tabcolsep}{3pt}
\caption{ICD-10 structural controls on all 200 test records. Micro-F1 uses official labels and counts failures as empty predictions. D/P denote diagnosis/procedure. Selection-only and recovery-only controls isolate each change; the joint control applies both before testing. Its full-program outputs and those for the frozen removals share the recovery-only reference. Bold marks the best values within each control group.}
\label{tab:structure}
\begin{tabular}{@{}lrrrr@{}}
\toprule
Workflow & D-F1 & P-F1 & Mean & Fail\\
\midrule
\structurerows
\bottomrule
\end{tabular}
\end{table}

Under the original selection rule, we compared the two workflows on records both completed. Structural editing increased mean F1 over prompt-only revision by 1.73 points on ICD-9 (95\% CI $-0.43$ to 3.99) and 4.90 on ICD-10 (2.13--7.75). On ICD-10, the prompt-only workflow failed on 78 records. A mismatch between lists and objects accounted for 75 failures. Across all 200 records, mean F1 was 17.52\% for prompt-only revision and 28.94\% for RSI-ICD.

Scoring all validation records changed the selected prompt-only workflow from round~2 to round~1. It reached 25.91\% mean F1 with two failures, leaving a 3.03-point difference in favor of RSI-ICD (95\% CI 0.98--5.22, Table~\ref{tab:structure}). Applying shared format recovery alone raised the original prompt-only workflow to 22.91\% with five failures. RSI-ICD reached 28.97\% with no failures, a difference of 6.06 points (3.58--8.57).

With both controls in place, validation selected round~3 for RSI-ICD and round~1 for prompt-only revision (mean F1 27.48\% and 24.35\%). The test scores were 28.97\% and 27.42\%, a difference of 1.55 points (95\% CI $-0.55$ to 3.76). On the 196 records both workflows completed, the difference was 1.05 points ($-0.99$ to 3.24). RSI-ICD used 41,737 tokens per record compared with 81,561 for prompt-only revision, a reduction of 48.8\%.

\begin{table}[!t]
\centering\small
\caption{Independent optimization runs. Panel A reports reviewed mean F1 on the in-house common-success cohorts. Panel B reports official-label mean F1 on the same 200 ICD-10 test patients, with failure counts in parentheses and failures scored as empty predictions. No exp. removes cross-round experience. Raw FB uses original development feedback. Bold marks the highest F1 in each row.}
\label{tab:mechanism}
\textbf{A. In-house ICD}\par\smallskip
\setlength{\tabcolsep}{3pt}
\begin{tabular}{@{}rrrrrr@{}}
\toprule
Seed & $n$ & $W_0$ & RSI-ICD & No exp. & Raw FB\\
\midrule
\mechanismrows
\bottomrule
\end{tabular}
\par\smallskip
\textbf{B. MIMIC-IV-ICD-10}\par\smallskip
\setlength{\tabcolsep}{4pt}
\begin{tabular}{@{}lrrrr@{}}
\toprule
Run & $W_0$ & RSI-ICD & No exp. & GEPA\\
\midrule
\publicrepeatrows
\bottomrule
\end{tabular}
\par\smallskip
\parbox{\textwidth}{\footnotesize\raggedright
Panel B reports run~3 before the prespecified retry of one interrupted case. The retry reduced failures in the no-experience branch from two to one and raised its mean F1 from 25.25\% to 25.29\%. The resulting difference in favor of RSI-ICD was 1.57 points (95\% CI $-0.43$ to 3.58).}
\end{table}

In the three in-house runs, RSI-ICD gained 8.56, 23.55, and 15.45 points over $W_0$ on the respective common-success cohorts (Table~\ref{tab:mechanism}A). Mean F1 across runs was 72.80\% with memory and 72.56\% without it. The paired differences varied in sign ($-3.95$, $+11.44$, and $-6.78$ points). Reviewed feedback increased mean F1 over raw feedback by 5.08 and 7.54 points in the first two runs and reduced it by 5.45 points in the third. Of 100 records per run, the full workflow failed on 22 in the first run and two in each subsequent run.

On the same 200 ICD-10 test patients, RSI-ICD gained 8.55, 9.59, and 7.81 points over $W_0$ across three optimization runs (paired 95\% CIs [5.91, 11.30], [7.19, 12.17], and [5.52, 10.19], Table~\ref{tab:mechanism}B). Gains over the no-experience branch were 2.55, 2.57, and 1.61 points ([$-0.34$, 5.62], [0.29, 5.01], and [$-0.39$, 3.62]). Differences from GEPA were $-0.23$, $+5.90$, and $-0.60$ points ([$-2.53$, 2.04], [3.63, 8.31], and [$-2.97$, 1.78]).

\begin{table}[t]
\centering\small
\setlength{\tabcolsep}{3pt}
\caption{ICD-10 development-label noise. Each pair gives results for reviewed and raw feedback, respectively. Both branches accumulate experience. $n$ is the common-success count including $W_0$. All100 includes failures as empty predictions. Validation and test labels remain clean. Bold marks the higher F1 or lower failure count in each pair.}
\label{tab:noise}
\begin{tabular}{@{}rrrrr@{}}
\toprule
Noise & $n$ & Common F1 & All100 F1 & Fail\\
\midrule
\noiserows
\bottomrule
\end{tabular}
\end{table}

At 0\%, 10\%, and 30\% noise in the development labels, mean F1 differences between reviewed and raw feedback on common-success cases were $-3.56$, $+0.38$, and $-1.54$ points (Table~\ref{tab:noise}). All three paired intervals included zero. The reviewed branch had fewer failures at 10\% and 30\% noise. At 0\% noise, a list--object mismatch caused 77 failures and reduced mean F1 across all 100 records to 7.54\%.

At 0\% noise, all candidates completed 18 of 30 validation records. Selection on these 18 records favored round~1. Scoring all 30 records selected round~3. This workflow completed all 100 test records and reached 27.04\% mean F1, a gain of 19.50 points (95\% CI 15.03--24.17) over round~1. It scored 6.56 points above $W_0$ (2.91--10.38) and differed from the raw-feedback workflow by $-0.69$ points ($-4.09$ to 2.81).

On 99 shared ICD-10 records, mean F1 reached 27.95\% with no prior experience, 27.11\% with experience from a related domain, and 28.79\% with experience from a different domain. The initial workflow scored 20.48\%. All pairwise intervals among the three evolved workflows included zero.

\subsection{Trace-Level Mechanisms}
\begin{figure*}[t]
\centering\includegraphics[width=\textwidth]{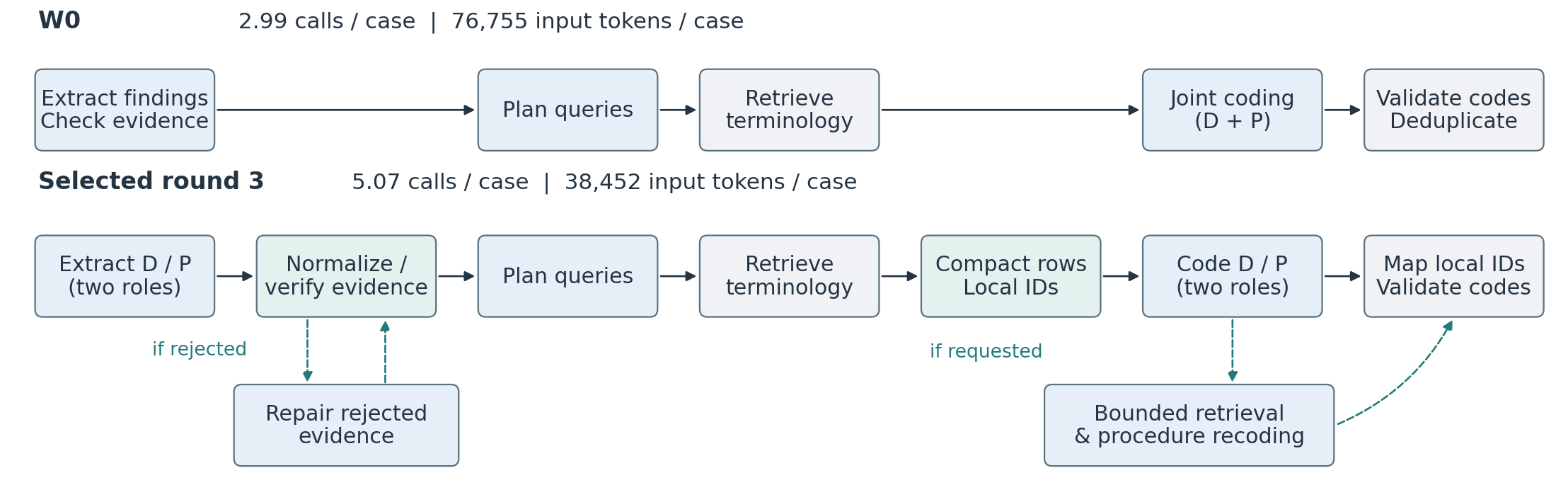}
\caption{Actual archived ICD-10 workflow routes before and after evolution. Arrows denote information flow. Model roles execute sequentially. Dashed branches run conditionally. The displayed cost statistics use the same 188 common-success records.}
\label{fig:actual}
\end{figure*}

The selected ICD-10 program extracts diagnoses and procedures separately, repairs rejected evidence, and assigns local identifiers to compact candidate entries (Figure~\ref{fig:actual}). Each path then selects its own codes. The procedure path can request one further round of retrieval and coding. Deterministic rules map local identifiers to codes and validate the evidence.

In the 24 cases sampled for improvement or regression, the first difference between workflows arose during extraction in 13 cases, evidence handling in seven, retrieval in three, and code selection in one. The Codex analyses linked 21 explanations directly to execution traces. Three remained plausible but could not be isolated.

The full workflow invoked evidence repair on 16 of 200 records and procedure recoding on 35. In the ablation analysis (Table~\ref{tab:structure}), mean F1 was 28.97\% for the full workflow, 29.28\% without evidence normalization and repair, and 29.52\% without the retrieval retry. The differences between the full workflow and the respective ablations were $-0.31$ points (95\% CI $-1.87$ to 1.27) and $-0.55$ points ($-2.67$ to 1.60). All three workflows completed every record. Mean token use per record was 41,953 for the full workflow, 41,594 without evidence repair, and 40,082 without the retrieval retry. Neither component showed a clear incremental F1 gain on this cohort. Disabling the retry reduced token use by 4.5\%.